\documentclass[11pt,letterpaper]{article}
\usepackage[T1]{fontenc}
\usepackage[utf8]{inputenc}
\usepackage{lmodern}
\usepackage[margin=1in]{geometry}
\usepackage{microtype}
\usepackage{amsmath}
\usepackage{graphicx}
\usepackage{booktabs,tabularx,ragged2e}
\usepackage{caption,placeins}
\usepackage{xcolor}
\usepackage{url}
\usepackage[unicode,colorlinks=true,linktoc=all]{hyperref}
\definecolor{refblue}{RGB}{26,52,170}
\definecolor{urlblue}{RGB}{18,72,119}
\hypersetup{
  pdftitle={Bilge or Qwen? How Response Formats and Decision Thresholds Shape Rating Predictions from Turkish Reviews},
  pdfauthor={İsmail Burak Yavru},
  pdfsubject={Preprint in natural language processing},
  pdfkeywords={Turkish natural language processing, rating prediction, language model evaluation, option order, decision thresholds},
  linkcolor=refblue,citecolor=refblue,urlcolor=urlblue,
  bookmarksnumbered=true,bookmarksopen=false
}
\newcolumntype{L}{>{\RaggedRight\arraybackslash}X}
\newcolumntype{P}[1]{>{\RaggedRight\arraybackslash}p{#1}}
\newcommand{\floatnote}[1]{\par\vspace{3pt}\begin{minipage}{\linewidth}%
  \footnotesize\textit{Note.}\enspace #1\end{minipage}}
\title{Bilge or Qwen? How Response Formats\\
       and Decision Thresholds Shape\\
       Rating Predictions from Turkish Reviews}
\author{İsmail Burak Yavru\thanks{\raggedright Department of Management Information Systems,
  Bursa Uludağ University, 16059, Bursa, Türkiye.
  \newline E-mail: \href{mailto:burakyavru@uludag.edu.tr}{burakyavru@uludag.edu.tr}.
  \quad ORCID: \href{https://orcid.org/0000-0002-7364-6166}{0000-0002-7364-6166}.}}
\date{December 2026}

\begin{document}
\maketitle

\begin{abstract}
A model can rank high-rated reviews above low-rated ones yet predict nearly every rating as
low. We examined this discrepancy in \mbox{Bilge-9B-base} and \mbox{Qwen3-8B-Base} using 7,200
Turkish movie, product and hotel reviews in matched pairs and 2,400 additional movie and
product reviews. We compared two ways of combining prompts. One varied the class assigned to
each letter and the other varied the order of the options. Each fixed decision used four
queries. In a prespecified comparison on the additional reviews, varying the assignment
improved balanced accuracy by 26.72 percentage points more for Bilge than for Qwen on movies
(97.5\% interval 24.68--28.71) and by 22.00 points more on products (19.44--24.47). Qwen
retained higher balanced accuracy under both strategies. In exploratory analyses at a zero
threshold, averaging log probability ratios for Turkish words shifted the accuracy gap toward
Bilge across nine prompt pairs per domain. Bilge led in 11 of the 18 comparisons. Exchanging
which task wording preceded the review changed the winner in both domains. With the original
prompts on products, a cutoff from earlier reviews raised Qwen's word-based balanced accuracy
from 55.98\% to 90.51\% without changing its ranking of reviews. These results show why
evaluations should report how the scores order reviews, how the cutoff assigns classes and
which prompt decisions the reported accuracy averages.
\end{abstract}

\section{Introduction}\label{sec:1}

Consider a customer who praises a garment but returns it because it is too small. The review
contains evidence in both directions. To predict the accompanying rating, a classifier must
weigh that evidence. A language model prompted with two labeled options has an additional task.
It must associate each rating group with the symbol that happens to denote it in the current
prompt. An evaluator who moves the first option down a row can preserve that association or
reverse it. The two operations have different consequences.

This distinction matters when a researcher has enough resources to score several versions of a
prompt. Suppose a model consistently assigns high probability to A. Averaging predictions over
two row orders can preserve a strong preference for the same class. Changing what A means gives
that preference an opportunity to cancel. A large improvement under the second procedure could
reflect a particularly poor starting point. Ranking the models by that improvement alone would
reward sensitivity to the first procedure.

A related problem arises when the evaluator dispenses with letters. A comparison between the
Turkish words ``yüksek'' (high) and ``düşük'' (low) appears to offer a direct measure of rating
preference. The decision still requires a cutoff. A model can give high-rated reviews
systematically larger scores while favoring the word for low in both groups. In that case a
small number of predicted high ratings may coexist with excellent separation of the underlying
scores. An accuracy table alone cannot distinguish these possibilities.

We study both problems in Turkish reviews written by users of movie, e-commerce and hotel
platforms. The task predicts the rating group recorded with each review. Earlier work used the
order of rating categories to guide classification~\cite{pang2005}. We distinguish how well a
model orders reviews from how accurately it assigns each rating. We keep the two ends of the
scale and make no claim about the distinctions between adjacent star values.

We ask how a fixed query budget should be spent when two response layouts can be scored for
each of two prompts. The main comparison measures how much each model gains by varying the
class assigned to a letter rather than the row in which it appears. We test the difference
between these gains on previously unused reviews from the same sources. We then examine a
second decision facing an evaluator. If the model scores Turkish words directly, does the model
with higher accuracy also separate the rating groups more reliably?

\subsection{Review ratings and ordinal decisions}\label{sec:1.1}

HUMIR and SentiTurca make it possible to study recorded ratings in naturally occurring Turkish
text~\cite{ucan2016,altinok2025}. Ratings reflect individual judgments and platform practices. A
reviewer may assign more weight to a delivery problem than to product quality. A reader
evaluating the overall tone might make a different choice. This makes it important to state
which target provides the ground truth.

Göç and Başarslan~\cite{goc2024} compared four text representations across four classifiers on
English-language IMDb movie reviews. For Turkish e-commerce reviews, İncidelen and
Aydoğan~\cite{incidelen2025} compared language models fine-tuned on TRSAv1. Dagtekin~\cite{dagtekin2026}
combined lexical features with BERTurk embeddings to distinguish 13 emotion categories in
Turkish texts. These studies varied how the classifier represents the input. We keep the review
and model weights fixed and vary how the response options encode the rating.

Karakaş and Şimşek~\cite{karakas2026} evaluated conventional methods, fine-tuned encoders and
prompted models on Turkish e-commerce reviews. Their preprint identifies the neutral class as a
particular challenge. We restrict the comparison to low and high groups to allow a complete
crossing of the two class assignments and two row orders. This restriction simplifies the label
space and precludes a direct comparison with three-class results.

One approach to ordinal classification asks a language model to compare instances, as in
LAMPO~\cite{qin2024}. We form pairs after selecting reviews with similar observable features.
Each prompt contains only one member of the pair. We can therefore ask whether the two scores
are correctly ordered without supplying either review as a reference for the other. Y.~Wang et
al.~\cite{ywang2026} also distinguish positional consistency from predictive accuracy in ordinal
classification. We examine the additional condition that a single cutoff should separate two
correctly ordered reviews.

\subsection{Changing the option, its identifier and its position}\label{sec:1.2}

Research on multiple-choice questions has established that option order can change
accuracy~\cite{pezeshkpour2024}. A common permutation moves the correct content to a different row and
assigns it the identifier associated with that row. Zheng et~al.~\cite{zheng2024} shuffled and
removed option identifiers to distinguish token bias from position bias. Yang et
al.~\cite{yang2025} investigated how the symbols themselves affect performance, and Nowak et
al.~\cite{nowak2026} examined how option labels, answer positions and the distribution of correct
answers in few-shot examples influence predictions.

Dominguez-Olmedo et~al.~\cite[Appendix~C]{dominguezolmedo2024} enumerate four arrangements of a binary
question that separate response position from letter assignment. CalibraEval~\cite{hli2025}
defines four layouts for pairwise judgments and uses three of them to fit its calibration
function. On RewardBench, the position-swap objective alone gave higher accuracy than the
identifier-swap objective alone for ChatGPT. The reverse held for Qwen-72B by just 0.04
percentage points. Combining both objectives gave the highest accuracy for both models. This
result makes the size and direction of a model difference an empirical question even when the
layouts are fixed.

Fatemi et~al.~\cite[Appendix~H]{fatemi2026} use four combinations of option and identifier order in
a CalibraEval comparison with Guided Permutation Scoring. They report similar results with and
without a fitted calibration function on those views. Lee and Lee~\cite[Section~5.4]{lee2026} use
separate changes to labels and positions to trace bias across layers. We work with observable
output scores. For each template we compare two ways to select a pair of layouts and combine
their scores without fitting a transformation.

Chatterjee et~al.~\cite{chatterjee2024} introduced POSIX to measure how the likelihood of a given
response changes across prompts that preserve the same intent. For classification, the choice
of class words can also affect sensitivity to their order~\cite{yli2025}. A change in probability
need not cross a decision boundary. We retain both the signed scores and the resulting classes
so that we can identify changes that affect the final prediction.

\subsection{Response scoring and model rankings}\label{sec:1.3}

Alzahrani et~al.~\cite{alzahrani2024} documented changes in model rankings under different
answer-selection procedures, including scoring identifiers and scoring answer content. Cho et
al.~\cite{cho2026} showed how surface properties of answer choices influence likelihood-based
evaluation. Even the treatment of a space at the prompt boundary can affect
rankings~\cite{sanzguerrero2025}. The OLMES evaluation framework~\cite{gu2025} highlights the importance of
specifying the task formulation and likelihood normalization. We check the tokenization of both
candidate completions at the exact boundary of each prompt.

Yelmen~\cite{yelmen2026} evaluated five LLM judges on English and Turkish answers, reporting
Spearman correlations with hybrid reference scores alongside classification accuracy and
macro-F1. The distinction matters for review ratings because a score can order two reviews
correctly even when both scores fall on the same side of the decision threshold.

Two recent preprints narrow the question further. Katar et~al.~\cite{katar2026} found that scoring
lettered options on ARC-TR* changed the ranking of models by their mean score across four
Turkish benchmarks. They also reported tied scores under reduced precision. On 1,838 PIQA-TR
items, Öcalan et~al.~\cite{ocalan2026} found that 4-bit Bilge-9B selected B on 93.8\% of items,
while Qwen3-8B in BF16 selected A on 88.1\%. They studied adjustments to the option
distribution. The direction of a letter preference in one numerical configuration or benchmark
cannot be assumed to carry over to another.

Liusie et~al.~\cite{liusie2023} studied the effect of label words on review classification and
compared ways to adjust the decision boundary. Sun et~al.~\cite{sun2026} kept the definitions
fixed and reassigned them to different option names. They compared balanced accuracy at a fixed
threshold with AUC to determine whether the reassignment also changed the ranking of scores.
Here the rating categories keep their meanings. We ask whether a change in the relative
accuracy of two models persists when their thresholds come from earlier reviews.

Table~\ref{tab:1} identifies the comparison left open by these studies. The unit of analysis is
a review with a recorded rating group. We observe both models under every layout on the same
review, so we can identify the individual decisions responsible for the difference between
strategies. The additional sample then tests whether this difference recurs without matching.

\begin{table}[!htbp]
\centering\small
\caption{How related designs use variation in the answer options.}\label{tab:1}
\renewcommand{\arraystretch}{1.14}
\setlength{\tabcolsep}{5.5pt}
\begin{tabularx}{\linewidth}{@{}P{.224\linewidth}P{.306\linewidth}L@{}}
\toprule
\textbf{Study} & \textbf{What varies} & \textbf{Outcome or contrast} \\
\midrule
Dominguez-\allowbreak Olmedo et~al.~\cite{dominguezolmedo2024} & Position and letter in a survey question & Frequency of responses under different labels and positions \\
\addlinespace[2pt]
H.~Li et~al.~\cite{hli2025} & Objective used to fit a score transformation & Agreement and accuracy of pairwise judgments \\
\addlinespace[2pt]
Fatemi et~al.~\cite{fatemi2026} & Permutation policy and four-view baseline & Question accuracy at comparable query counts \\
\addlinespace[2pt]
Lee and Lee~\cite{lee2026} & Label and position separately & Layer profiles of the two effects \\
\addlinespace[2pt]
Liusie et~al.~\cite{liusie2023} & Class words and bias correction & Classification across review tasks \\
\addlinespace[2pt]
Sun et~al.~\cite{sun2026} & Definitions bound to option names & Changes in decisions and discrimination \\
\midrule
This study & Which two layouts are averaged for each prompt & Between-model difference in accuracy gains on the same reviews \\
\bottomrule
\end{tabularx}
\floatnote{Each row describes the part of the study closest to the present comparison. The four
binary layouts are an established control.}
\end{table}

\subsection{Research questions}\label{sec:1.4}

\noindent\textbf{RQ1.}\enspace With four queries per decision, does varying the mapping between
letters and classes increase balanced accuracy relative to varying row order more for Bilge
than for Qwen? Does the difference recur outside the matched sample?\par\smallskip

\noindent\textbf{RQ2a.}\enspace When a model ranks a high-rated review above a low-rated one,
how often does a single cutoff classify both correctly? What does near-chance balanced accuracy
reveal about that ordering?\par\smallskip

\noindent\textbf{RQ2b.}\enspace How do the response format, the placement of the review and the
choice of threshold affect the accuracy gap between Bilge and Qwen?\par\medskip

We fixed the primary movie and product comparison after the pilot and before scoring the main
sample. After inspecting the matched results, we specified a directional test in a dated
extension plan before scoring the new reviews. Only the original \mbox{A/B} prompt pair on
movies and products enters that joint test. Neither stage was publicly preregistered. The
prompt grid, score decomposition and retrospective threshold analyses are exploratory.

\FloatBarrier

\section{Material and method}\label{sec:2}

\subsection{Data and sampling}\label{sec:2.1}

\subsubsection{Review sources and eligibility}\label{sec:2.1.1}

HUMIR contains Beyazperde movie reviews and Otelpuan hotel reviews~\cite{ucan2016,ucannd}. Its
creators sampled positive reviews to balance the two groups. The e-commerce component of
SentiTurca draws from Hepsiburada and Trendyol~\cite{altinok2025,turkishnlpsuitend}. Its authors describe
filtering some reviews whose writers said they assigned five stars for visibility. The released
labels remain proxies for the ratings that users chose to report. We used the original Turkish
text without translation, synthetic augmentation or manual relabeling.

We used the binary labels released with HUMIR, based on the movie and hotel rating bands shown
in Table~\ref{tab:2}~\cite{ucannd}. SentiTurca records product ratings on a scale of one to five
stars~\cite{altinok2025}. We classified ratings of 1--2 as low and 4--5 as high and excluded
three-star reviews. For duplicate detection we normalized Unicode to NFC, applied Turkish-aware
lowercasing and collapsed runs of non-word characters to spaces. We removed empty keys and
every occurrence of a repeated key across eligible sources and splits. The Turkish multidomain
product review collection~\cite{demirtasnd} contributed to this check only. We retained the original
text for scoring.

\begin{table}[!htbp]
\centering\small
\caption{Review counts after filtering and at each evaluation stage.}\label{tab:2}
\renewcommand{\arraystretch}{1.14}
\setlength{\tabcolsep}{3pt}
\begin{tabular*}{\linewidth}{@{\extracolsep{\fill}}llrrrr@{}}
\toprule
\textbf{Domain} & \textbf{Low vs. high} & \textbf{Test} & \textbf{Pairs} & \textbf{New low} & \textbf{New high} \\
\midrule
Movies & 1--2 vs. 4--5 stars & 26,388 & 1,200 & 602 & 598 \\
Products & 1--2 vs. 4--5 stars & 12,087 & 1,200 & 351 & 849 \\
Hotels & 0--40 vs. 80--100 & 5,511 & 1,200 & --- & --- \\
\bottomrule
\end{tabular*}
\floatnote{Test counts precede pilot exclusions. Each selected pair contains two reviews. Hotel
ratings use a 100-point scale. No additional hotel reviews were scored.}
\end{table}

\subsubsection{Matching and exclusions}\label{sec:2.1.2}

We matched reviews on features that might distinguish the rating groups without requiring a
model to interpret the text. Paul~\cite{paul2017} used matching to examine associations between
textual features and class labels. The choice of matching variables determines which shortcut
the analysis can test. In a different domain, Yavru~\cite{yavru2026} found that matching on
activity intensity changed macro-F1 from 0.709 to 0.701 for an accelerometer-only RBF-SVM. In
our setting, we matched on review length and the presence of selected punctuation, capital
letters and digits.

We counted runs of Unicode word characters. Three binary features marked the presence of
punctuation (a period, exclamation mark or question mark), an uppercase character and a digit,
respectively. Within each domain and exact feature combination, we separately sorted the low
and high groups by hashed identifier and paired them without replacement. A pair could contain
different authors and different items. A classifier restricted to these four features assigns
both members the same score.

Per domain we reserved 240 reference reviews, 120 matched pairs and 120 training reviews for
the pilot and threshold analyses. After applying the exclusions, 11,059 movie pairs, 3,107
product pairs and 1,314 hotel pairs remained eligible. We selected 1,200 pairs per domain in
deterministic hash order. The 7,200 main reviews shared no identifier or normalized text with
the 1,800 reserved records.

We treated hotels as exploratory because the matching features exposed a sharp distribution
shift. Among high-rated hotel reviews, 99.54\% of training texts and 30.67\% of test texts
contained the specified punctuation. None of the matched hotel reviews did. Only 20 of the
1,200 matched hotel pairs occupied a feature combination represented by both classes in the
remaining training set, compared with 1,186 movie and 1,197 product pairs.

\subsubsection{Replication without matching}\label{sec:2.1.3}

We drew new reviews from the same source test splits after excluding all 9,000 earlier records.
The remaining movie pool contained 11,807 low and 11,701 high ratings. The product pool
contained 2,142 low and 7,065 high ratings. We selected 1,200 reviews per domain in hash order
within class. We applied the class proportions of the cleaned test split before the pilot and
main exclusions, rounding the low count to the nearest integer. This distinction matters for
products, where removing the earlier balanced sample increased the proportion of high ratings
in the remaining pool.

Reconstructing the selections from the pinned sources reproduced the sample manifest and
confirmed zero overlap in identifiers or normalized texts. Earlier conventional classifiers had
been assessed on the wider source pool. The replication tests the two language models on
previously unused reviews from familiar datasets. It provides no guarantee of separation by
user, item, time or platform.

Neither source provides author or item identifiers for grouping these reviews. As a check for
similar wording, we compared each new normalized text with the 9,000 prior records and every
other new text. We used the Jaccard similarity of sets of overlapping five-character sequences,
including spaces. For keys shorter than five characters we used the whole key. We repeated the
primary comparison after excluding every new review with a match at or above 0.80, then
repeated this check at 0.90.

\subsection{Evaluation protocol}\label{sec:2.2}

\subsubsection{Models, templates and scores}\label{sec:2.2.1}

We evaluated \mbox{Bilge-9B-base}~\cite{tubitakbilgemnd} and \mbox{Qwen3-8B-Base}~\cite{qwenteamnd} without
demonstrations, fine-tuning or a chat template. The original prompt pair, designated T1 and T4
throughout, differs in wording, block order and answer cue. The extension added controlled
pairs \mbox{T1/T2}, \mbox{T3/T4} and \mbox{T5/T6}. Within each pair only the positions of the
review and task blocks exchange. Odd-numbered templates place the review first.
Appendix~\ref{sec:A} specifies the prompts.

For each input, we appended each candidate with one leading space and checked that tokenization
preserved the prefix. We added no special tokens and applied no truncation. We computed the log
probability of the high continuation minus that of the low continuation. For a single token on
each side this equals the difference between the corresponding logits. Larger margins favor
high ratings. We predicted high only when the averaged margin strictly exceeded the cutoff,
which was zero unless specified otherwise.

The original run used \mbox{A/B}. The extension selected \mbox{X/Y} as the first alternative in
a fixed list that passed both tokenizers' single-token checks. For the word condition we
removed the identifiers, displayed the two Turkish rating words on separate lines and scored
the words themselves. Every candidate in the scored data occupied one token. Summed and
length-normalized log probabilities therefore gave identical word decisions. In
instruction-tuned models, the answer selected from first-token probabilities can differ from
the answer extracted from the generated text~\cite{xwang2024}.

\begin{table}[!htbp]
\centering\small
\caption{Layouts with the high-rating class and its position varied independently.}\label{tab:3}
\renewcommand{\arraystretch}{1.14}
\setlength{\tabcolsep}{3pt}
\begin{tabular*}{\linewidth}{@{\extracolsep{\fill}}cllcc@{}}
\toprule
\textbf{Layout} & \textbf{First row} & \textbf{Second row} & \textbf{High token} & \textbf{High position} \\
\midrule
1 & A) yüksek & B) düşük & A & First \\
2 & A) düşük & B) yüksek & B & Second \\
3 & B) düşük & A) yüksek & A & Second \\
4 & B) yüksek & A) düşük & B & First \\
\bottomrule
\end{tabular*}
\floatnote{\mbox{X/Y} replaces \mbox{A/B} in the same four layouts. The word rule uses one copy
of each order without letters.}
\end{table}

\subsubsection{Equal query counts per decision}\label{sec:2.2.2}

We first averaged each layout's two margins across the selected templates. Denote the results
in Table~\ref{tab:3} order by $s_1$ through $s_4$. Mapping averaging (M) combines layouts 1 and
2 for an A-first decision and 3 and 4 for a B-first decision. Row averaging (R) combines 1 and
3 with A assigned to high and 2 and 4 with A assigned to low. A diagonal control (D) combines 1
and 4 or 2 and 3, keeping the high option in the same row.

A fixed decision uses two layouts under each of two templates, for four queries. We average the
four margins before applying the cutoff. For each strategy we report the mean accuracy of its
two variants. The complete comparison reuses the same eight symbolic scores per review across
M, R and D. Mean accuracy describes an equal chance of choosing either variant. An evaluator
who needs a single prediction must fix a variant or use a different rule, such as averaging all
eight margins.

The word rule averages the two word orders across two templates to produce one four-query
decision. We compare this rule with each fixed symbolic variant as well as their mean
performance. For a single template, M, R and the word rule use two queries per decision. A
further control pools all four symbolic layouts for one template. Equal query counts need not
imply equal token counts or inference costs.

\subsubsection{Why the two strategies can disagree}\label{sec:2.2.3}

An exact decomposition clarifies what the comparison measures. Let $\mu$ be the mean of the
four layout scores. Define three contrasts, each on the same scale as $\mu$.

\[
  \begin{aligned}
    \alpha &= \frac{s_1 - s_2 + s_3 - s_4}{4} \\[4pt]
    \beta  &= \frac{s_1 - s_2 - s_3 + s_4}{4} \\[4pt]
    \gamma &= \frac{s_1 + s_2 - s_3 - s_4}{4}
  \end{aligned}
\]

The two R margins are $\mu \pm \alpha$, the two D margins are $\mu \pm \beta$ and the two M
margins are $\mu \pm \gamma$. Here $\alpha$ indexes which letter denotes high, $\beta$ indexes
which row contains high, and $\gamma$ indexes which letter comes first. M removes both the
letter-assignment and high-row contrasts while retaining variation by the first letter. R
retains variation by the assignment. These are algebraic contrasts of observed scores. They do
not identify separate mechanisms inside the model.

At a common cutoff, disagreement between a strategy's two variants gives the review half
credit. When the variants agree, both predict the class implied by their mean $\mu$. Hence M
and R differ in correctness only if exactly one strategy has disagreeing variants. We weight
the classes equally when summing improvements and losses. This argument concerns a shared
cutoff and need not hold for separately fitted thresholds.

\subsubsection{Outcomes and uncertainty}\label{sec:2.2.4}

Balanced accuracy (BA) is the mean of low- and high-class recall. It gives equal weight to the
two rating groups even when they differ in size. We express the primary contrast in percentage
points.

\[
  \Delta = (\mathrm{BA}\text{ of } M - \mathrm{BA}\text{ of } R)\text{ for Bilge}
         - (\mathrm{BA}\text{ of } M - \mathrm{BA}\text{ of } R)\text{ for Qwen}
\]

We used 10,000 percentile bootstrap draws per domain. Each draw kept all predictions for the
sampled unit together across models and layouts. We resampled intact pairs in the matched
cohort and resampled new reviews within class at the observed class counts. The joint criterion
required the lower endpoints of both two-sided 97.5\% intervals to exceed zero, applying a
Bonferroni adjustment for the two domains within each stage. The remaining intervals are
exploratory, pointwise 95\% intervals except for the simultaneous band in
Section~\ref{sec:2.2.6}. All intervals condition on the chosen prompts and checkpoints.

We also compared the margins of the two matched reviews. A correctly ordered pair earns one
point for a larger high-rating margin and half a point for a tie. Classifying both correctly
requires the low margin to fall at or below the cutoff and the high margin to exceed it. For
unmatched data we use the area under the receiver operating characteristic curve (AUROC), which
compares every high review to every low review and gives ties half weight. The matched ordering
rate and AUROC average over different sets of comparisons.

\subsubsection{Labeled thresholds and supervised references}\label{sec:2.2.5}

Earlier studies used content-free inputs, domain context and batch statistics to adjust class
scores~\cite{zhao2021,fei2023,zhou2024}. The timing and source of a cutoff matter for interpreting
accuracy. For the A-first version of M, we originally set each model's cutoff within each
domain to the midpoint of the median scores of 60 low and 60 high training reviews. We chose
this rule after seeing the matched results and froze the cutoffs before scoring the new
reviews. The intervals for this transfer condition on these values.

We also examined offsets for individual symbolic layouts on the matched reviews. One correction
subtracts the corresponding mean score over 120 balanced pilot pairs. The other, adapted from
Öcalan et~al.~\cite{ocalan2026}, uses the log odds of the mean pilot probability for high among the
two options. Neither formula uses individual labels, although selection balanced the pilot
classes.

For a retrospective comparison, we estimated separate cutoffs for the word score and for each
\mbox{A/B} variant of M and R. We used the midpoint of the low and high score medians on 1,200
earlier matched pairs per model and domain. For words we also transferred this cutoff across
domains. We used no new test labels to estimate a cutoff. In each bootstrap draw we resampled
the earlier pairs, refitted the cutoffs and independently resampled the new reviews within
class. We preserved the direction of the scores even when the high group had a lower median.
These analyses use earlier evaluation labels and are supervised.

For context, we fitted class-balanced logistic regression separately in each domain using
either the four standardized matching features or word unigrams and bigrams weighted by term
frequency--inverse document frequency (TF-IDF). We used sublinear term frequency, a minimum
document frequency of three and at most 90,000 features. The training samples contained 26,354
movie, 58,542 product and 5,219 hotel reviews after reserving the threshold records. The
supervised comparisons condition on the fitted classifiers. They reflect a different level of
access to labels from the primary zero-shot comparison.

\subsubsection{How prompt pairs and score aggregation affect the model gap}\label{sec:2.2.6}

We formed all nine pairs of one review-first template (T1, T3 or T5) and one task-first
template (T2, T4 or T6). Under each pair we calculated the balanced accuracy of Bilge minus
that of Qwen. We call this difference the model gap. For each pair we subtracted the gap under
\mbox{A/B} mapping averaging from the gap under word scoring. A positive shift means the gap
moved toward Bilge, even if Qwen retained higher accuracy. We used the zero threshold
throughout this comparison.

To compare the same two task wordings, we contrasted \mbox{T1+T4} with \mbox{T3+T2}. In T1 the
review precedes the question. In T4 it follows the instruction. The \mbox{T3+T2} pair reverses
these placements while preserving each task's wording and answer cue. This changes the pairing
of wording with position. It cannot identify a single effect of putting the review first.

The nine pairs within each domain reuse prompts and reviews. We kept the nine shifts together
when resampling each review and drew independently by domain. For a simultaneous 95\% band we
took the largest absolute deviation from the observed shift over all 18 cells in each of 10,000
draws. We added and subtracted the 95th percentile of those maxima from each estimate. The band
concerns only these 18 shifts. We chose this set after examining the data. We also computed an
equally weighted mean across the nine pairs per domain in each draw.

Finally, we checked two alternatives to averaging log probability ratios. With $p$ and $q$
denoting the probabilities of the high and low tokens, we averaged either $(p-q)/(p+q)$ or $p-q$ over the same prompts. The first rescales each score within the two candidates. The second
weights that rescaled score by the total probability $p+q$ assigned to the candidates. Both
rules use a zero cutoff. Appendix~\ref{sec:B} reports these checks and a separate sensitivity
analysis for review exclusions.

\FloatBarrier

\section{Results and discussion}\label{sec:3}

\subsection{Results}\label{sec:3.1}

\subsubsection{The difference in gains replicated in both domains}\label{sec:3.1.1}

Table~\ref{tab:4} reports balanced accuracy for each model under both strategies. In the
matched sample Bilge gained 25.35 points more than Qwen on movies and 25.40 more on products.
In the new samples, the corresponding estimates were 26.72 and 22.00 points. Both replication
intervals excluded zero in the predicted direction. The hotel estimate was larger, but the
feature shift described in Section~\ref{sec:2.1} makes its magnitude difficult to generalize.

\begin{table}[!htbp]
\centering\small
\caption{Balanced accuracy and the difference in mapping gains with \mbox{A/B}.}\label{tab:4}
\renewcommand{\arraystretch}{1.14}
\setlength{\tabcolsep}{3pt}
\begin{tabular*}{\linewidth}{@{\extracolsep{\fill}}lrrrrrr@{}}
\toprule
\textbf{Sample} & \textbf{Bilge M} & \textbf{Bilge R} & \textbf{Qwen M} & \textbf{Qwen R} & \textbf{$\Delta$} & \textbf{Interval} \\
\midrule
Movies, paired & 76.08 & 50.46 & 92.44 & 92.17 & 25.35 & 23.98--26.77 \\
Products, paired & 75.85 & 50.00 & 82.71 & 82.25 & 25.40 & 23.83--26.94 \\
Hotels, paired & 82.21 & 50.02 & 94.98 & 94.33 & 31.54 & 30.42--32.69 \\
\addlinespace[3pt]
Movies, new & 77.84 & 50.50 & 92.65 & 92.02 & 26.72 & 24.68--28.71 \\
Products, new & 72.84 & 50.00 & 84.07 & 83.23 & 22.00 & 19.44--24.47 \\
\bottomrule
\end{tabular*}
\floatnote{M varies the mapping and R varies the row order. BA is in percent. $\Delta$ and
intervals are in percentage points, computed before rounding. Intervals are 97.5\% for movies
and products and 95\% for hotels. All rows use \mbox{T1+T4}.}
\end{table}

On the new movie reviews, Bilge improved by 27.35 points under M and Qwen by 0.63. On products,
the gains were 22.84 and 0.84 points. Qwen started from a much higher R score in both domains
and remained ahead under M. Its advantage under M was 14.81 points on movies (95\% interval
12.85--16.80) and 11.23 on products (8.80--13.74). Thus a positive $\Delta$ and higher absolute
accuracy for Qwen describe the same data.

\subsubsection{Similar classification accuracy can hide different rankings}\label{sec:3.1.2}

With R and A denoting high, Bilge classified every one of the 2,400 matched product reviews as
high. When A denoted low, every prediction was low. The same pattern held for all 1,200 new
product reviews. Under either assignment, one class had perfect recall and the other zero
recall. Ordinary accuracy on the new products varied from 70.75\% to 29.25\% between the two
assignments. Both gave 50\% BA. This outcome came from a deterministic dependence on the
assigned letter.

Table~\ref{tab:5} applies the decomposition in Section~\ref{sec:2.2.3} and shows where the
mapping gain came from. On 395 new product reviews the two variants disagreed under both
strategies, giving each strategy half credit. On the other 805 reviews the two M variants
agreed. Both were correct on 725 and both were wrong on 80. Giving each class equal weight, the
improvements contributed 27.95 points and the losses removed 5.11 points. For Qwen, M and R
provided the same credit on 1,107 product reviews. M improved 60 and harmed 33.

\begin{table}[!htbp]
\centering\small
\caption{Review-level changes in credit when moving from R to M.}\label{tab:5}
\renewcommand{\arraystretch}{1.14}
\setlength{\tabcolsep}{3pt}
\begin{tabular*}{\linewidth}{@{\extracolsep{\fill}}llrrrrr@{}}
\toprule
\textbf{Domain} & \textbf{Model} & \textbf{Improved} & \textbf{Worse} & \textbf{Equal} & \textbf{Gain (pp)} & \textbf{Loss (pp)} \\
\midrule
Movies & Bilge & 790 & 135 & 275 & 32.95 & $-5.61$ \\
Movies & Qwen & 25 & 10 & 1,165 & 1.04 & $-0.42$ \\
\addlinespace[3pt]
Products & Bilge & 725 & 80 & 395 & 27.95 & $-5.11$ \\
Products & Qwen & 60 & 33 & 1,107 & 1.85 & $-1.01$ \\
\bottomrule
\end{tabular*}
\floatnote{Each row covers 1,200 new reviews. A change is worth half a correct decision. The
class-weighted gain and loss sum to $M-R$ in percentage points (pp), up to rounding.}
\end{table}

The diagonal control also changed the mapping. Its BA for Bilge was 69.44\% on new movies and
65.08\% on new products, below M in both domains. Combining all eight scores gave 77.66\% and
78.58\%, respectively. Keeping the high option in one row, keeping A first and averaging over
every layout consequently led to different outcomes even on the same reviews.

The movie results reveal a different problem. Under R, Bilge approached 50\% BA for both
assignments. Yet when A meant high, a randomly chosen high-rated review outranked a low-rated
one in 90.95\% of comparisons, counting ties at half weight. When B meant high, the
corresponding value was 32.39\% (Table~\ref{tab:6}). Qwen's AUROC exceeded 98\% with either
assignment.

\begin{table}[!htbp]
\centering\small
\caption{Row averaging under each assignment of the high-rating letter.}\label{tab:6}
\renewcommand{\arraystretch}{1.14}
\setlength{\tabcolsep}{3pt}
\begin{tabular*}{\linewidth}{@{\extracolsep{\fill}}llcrrr@{}}
\toprule
\textbf{Domain} & \textbf{Model} & \textbf{High letter} & \textbf{BA at zero} & \textbf{BA at transfer} & \textbf{AUROC} \\
\midrule
Movies & Bilge & A & 51.33 & 83.42 & 90.95 \\
Movies & Bilge & B & 49.67 & 36.16 & 32.39 \\
Movies & Qwen & A & 92.15 & 94.16 & 98.13 \\
Movies & Qwen & B & 91.90 & 92.82 & 98.12 \\
\addlinespace[3pt]
Products & Bilge & A & 50.00 & 62.67 & 67.91 \\
Products & Bilge & B & 50.00 & 57.16 & 59.43 \\
Products & Qwen & A & 82.87 & 90.76 & 95.89 \\
Products & Qwen & B & 83.60 & 92.73 & 97.12 \\
\bottomrule
\end{tabular*}
\floatnote{New reviews, \mbox{A/B} and \mbox{T1+T4}. All metrics are percentages. Each transfer
uses a separate midpoint of the two class medians from the 1,200 earlier pairs in that domain.
AUROC is independent of the cutoff.}
\end{table}

On movies, transferring the cutoff raised Bilge's BA to 83.42\% with A denoting high and
reduced it to 36.16\% with B denoting high. The respective AUROC intervals were 89.27--92.51\%
and 29.33--35.47\%. Moving a cutoff cannot reverse the order of the scores. The R average
therefore combines a rule that separates the groups well with a rule that tends to rank them in
the wrong order.

When we estimated a separate cutoff for each M and R variant, $\Delta$ remained positive at
24.53 points for movies (22.65--26.45) and 18.58 for products (16.18--20.37). Replacing BA by
AUROC in the same contrast gave 30.69 points (29.30--32.02) and 22.10 (20.53--23.58),
respectively. We calculated each variant's AUROC before averaging. The original \mbox{A/B}
difference thus extends to discrimination under \mbox{T1+T4}.

\subsubsection{The magnitude depended on the symbols and template}\label{sec:3.1.3}

\begin{figure}[!htbp]
\centering
\includegraphics[width=\linewidth]{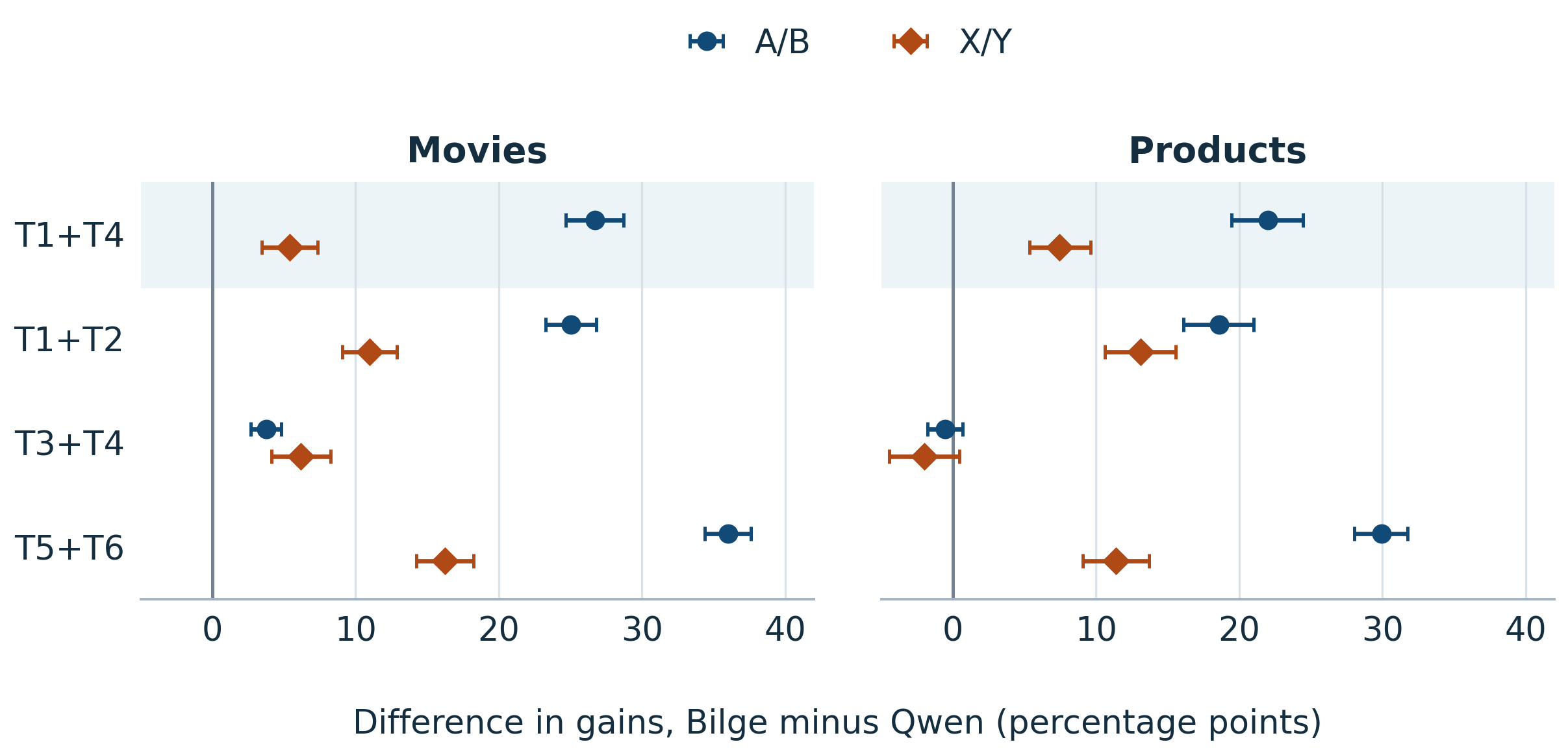}
\caption{Differences in mapping gains across template pairs.}\label{fig:1}
\floatnote{Points show $\Delta$ for the new reviews. The shaded row marks the original
\mbox{T1+T4} comparison. Bars show 97.5\% bootstrap intervals for \mbox{A/B} in that row and
exploratory 95\% intervals elsewhere. Zero denotes equal gains.}
\end{figure}

Replacing \mbox{A/B} with \mbox{X/Y} reduced $\Delta$ to 5.39 points on new movies and 7.45
points on new products for \mbox{T1+T4} (Figure~\ref{fig:1}). The paired changes relative to
\mbox{A/B} were $-21.33$ points (95\% interval $-23.54$ to $-19.07$) and $-14.55$ points
($-17.12$ to $-11.99$). For Bilge, \mbox{X/Y} both raised R and lowered M. For example, movie
BA under R rose from 50.50\% to 59.17\%, while M fell from 77.84\% to 67.11\%.

The three controlled template pairs span a wider range than the two primary estimates suggest.
For products, $\Delta$ with \mbox{A/B} ranged from $-0.55$ points for \mbox{T3+T4} ($-1.76$ to
0.68) to 29.96 for \mbox{T5+T6} (28.04 to 31.77). Within the original pair we could also spend
four queries on all layouts of just one template. Bilge scored 73.59\% on movies with T1 and
87.58\% with T4. On products the same comparison ran in the opposite direction, from 75.46\% to
67.55\%. A budget of four queries therefore leaves consequential choices about both wording and
layout.

\subsubsection{A shift in the model gap need not change the winner}\label{sec:3.1.4}

With \mbox{T1+T4} and a zero cutoff, Bilge led in both new samples when we scored the Turkish
words directly. Table~\ref{tab:7} separates the two fixed symbolic rules to show that Qwen's
original advantage held with either initial letter. Moving from mean \mbox{A/B} mapping
performance to the word rule shifted the Bilge-minus-Qwen gap by 32.06 points for movies
(29.31--34.86) and 31.41 points for products (28.11--34.72). The analogous shifts in the
earlier matched samples were 32.65 and 27.02 points.

\begin{table}[!htbp]
\centering\small
\caption{Four-query decisions with \mbox{A/B}, \mbox{X/Y} and direct word responses.}\label{tab:7}
\renewcommand{\arraystretch}{1.14}
\setlength{\tabcolsep}{3pt}
\begin{tabular*}{\linewidth}{@{\extracolsep{\fill}}llrrrrr@{}}
\toprule
\textbf{Domain} & \textbf{Model} & \textbf{A first} & \textbf{B first} & \textbf{\mbox{X/Y} M} & \textbf{Words} & \textbf{High (\%)} \\
\midrule
Movies & Bilge & 75.25 & 80.44 & 67.11 & 91.84 & 51.50 \\
Movies & Qwen & 91.23 & 94.07 & 92.36 & 74.58 & 25.17 \\
\addlinespace[3pt]
Products & Bilge & 74.13 & 71.54 & 64.18 & 76.16 & 69.50 \\
Products & Qwen & 80.11 & 88.02 & 82.21 & 55.98 & 8.75 \\
\bottomrule
\end{tabular*}
\floatnote{New samples, \mbox{T1+T4}. The first four numerical columns give BA (\%). A first
and B first are the two variants of M. \mbox{X/Y} M averages the two analogous accuracies. The
final column gives the percentage classified as high with words.}
\end{table}

The order of the two words still mattered. Before we pooled orders, changing from high first to
low first switched 818 of Bilge's 1,200 movie decisions and 1,003 of its 1,200 product
decisions. For Qwen the counts were 311 and 227. Every switch ran from high to low. With Bilge
on movies, high first alone yielded 69.10\% BA and low first alone 62.21\%. Averaging both
orders before thresholding yielded 91.84\%. Each single order used two queries compared with
four for the pooled decision.

In single-template comparisons, Qwen led under \mbox{A/B} mapping averaging in all 12
combinations of domain and template. With words, Bilge led in all six comparisons that placed
the review last and in one of six that placed it first. Pooling both placements within each of
the three wording families gave Bilge the lead in three of six word comparisons.

\begin{figure}[!htbp]
\centering
\includegraphics[width=\linewidth]{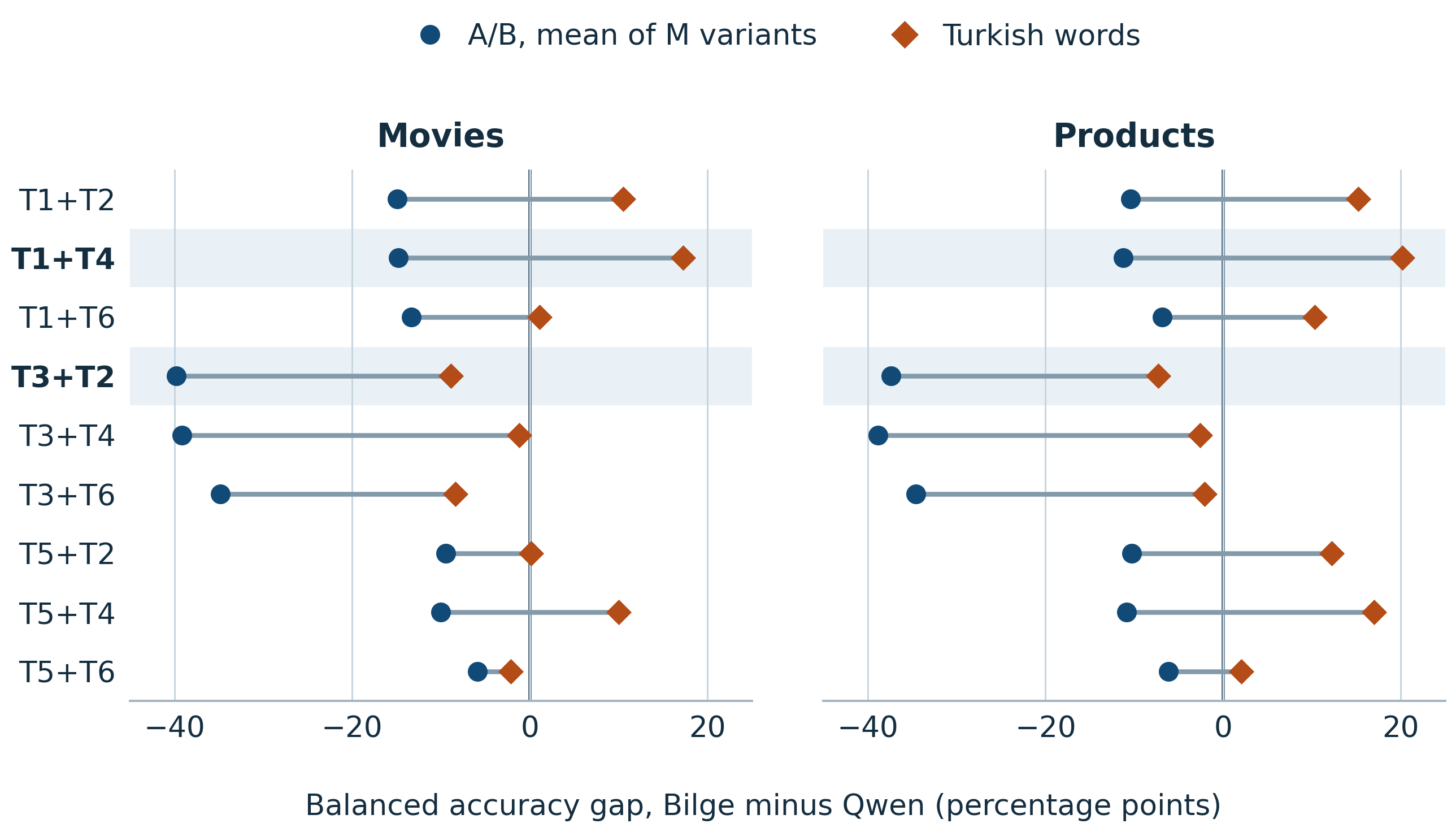}
\caption{How the response format changes the accuracy gap at zero.}\label{fig:2}
\floatnote{Positive gaps favor Bilge. Each line joins two rules applied to the same reviews.
The shaded pairs use the same two task wordings in opposite placements. \mbox{A/B} averages the
accuracies of the two M variants. Each word decision combines both orders. The nine pairs share
templates and reviews.}
\end{figure}

Figure~\ref{fig:2} compares pairs under the same four-query budget per decision. Across the
nine pairs in each domain, Qwen led in all 18 comparisons of mean M accuracy. Bilge led with
words in five movie and six product comparisons. The shift in the model gap toward Bilge was
positive in all 18. Its average across the nine pairs was 22.30 points for movies
(20.53--24.05) and 25.71 for products (23.65--27.75). These averages describe a fixed set of
prompts.

The simultaneous 95\% band for the 18 shifts had a half-width of 4.59 points. In 17 cells the
lower limit exceeded zero. For movies with \mbox{T5+T6} the shift was 3.74 points ($-0.85$ to
8.33). All 18 shifts were also positive against each fixed M variant. One fixed-order result
qualifies the \mbox{A/B} comparison. Bilge led by 1.95 points for products with \mbox{T5+T4}
and A first, while Qwen led by 23.66 with B first.

\mbox{T1+T4} produced the largest word advantage for Bilge in both domains. With \mbox{T3+T2},
Bilge scored 73.51\% and Qwen 82.36\% on movies. The product scores were 58.05\% and 65.38\%.
Relative to \mbox{T3+T2}, the \mbox{T1+T4} word gap was 26.11 points larger on movies
(23.26--29.03) and 27.51 larger on products (24.25--30.82). Even the \mbox{A/B} contrast
$\Delta$ fell to 3.74 points on movies and $-2.19$ on products with \mbox{T3+T2}.

The word rankings reversed, but the \mbox{A/B} model gaps moved by almost as much. Subtracting
the corresponding \mbox{A/B} gap changes of 24.99 and 26.15 points left changes in the format
shift of 1.12 points on movies ($-2.22$ to 4.58) and 1.36 on products ($-2.35$ to 5.12). Both
intervals include zero. The data provide little evidence that these placements affect the word
rule more strongly than they affect mean M accuracy.

\subsubsection{Correct ordering did not guarantee two correct decisions}\label{sec:3.1.5}

On the original matched movies, Bilge's A-first M margins ordered 1,165 of 1,200 pairs
correctly. Only 545 of those pairs had both decisions correct at zero. With the cutoff from
training reviews, 468 pairs became fully correct and 61 lost that status. The net gain of 407
pairs left the ordering unchanged.

Among correctly ordered movie pairs, the fraction with both decisions correct rose from 46.78\%
to 81.72\% for Bilge and from 84.04\% to 88.62\% for Qwen (1,178 ordered pairs). On products
the corresponding increases were from 57.69\% to 75.07\% for Bilge (1,099 ordered pairs) and
from 60.57\% to 83.00\% for Qwen (1,159). There were no ties in these four comparisons.

\begin{table}[!htbp]
\centering\small
\caption{Transfer of the original A-first \mbox{A/B} thresholds to new reviews.}\label{tab:8}
\renewcommand{\arraystretch}{1.14}
\setlength{\tabcolsep}{3pt}
\begin{tabular*}{\linewidth}{@{\extracolsep{\fill}}llrrrrr@{}}
\toprule
\textbf{Domain} & \textbf{Model} & \textbf{Cutoff} & \textbf{Zero} & \textbf{Frozen} & \textbf{Change} & \textbf{95\% interval} \\
\midrule
Movies & Bilge & 0.1194 & 75.25 & 89.74 & 14.49 & 12.00--16.82 \\
Movies & Qwen & $-0.3028$ & 91.23 & 93.49 & 2.26 & 1.18--3.35 \\
\addlinespace[3pt]
Products & Bilge & 0.0310 & 74.13 & 83.39 & 9.26 & 6.95--11.71 \\
Products & Qwen & $-0.6535$ & 80.11 & 90.70 & 10.59 & 8.60--12.54 \\
\bottomrule
\end{tabular*}
\floatnote{BA (\%) at zero and at the fixed training cutoff. Changes and conditional intervals
are in percentage points. Each threshold used 60 low and 60 high training reviews. Decisions
use the A-first version of M with \mbox{T1+T4}.}
\end{table}

On new movies the frozen A-first cutoff in Table~\ref{tab:8} improved Bilge's BA by 14.49
points. On products it improved Qwen's by 10.59 points. Counts and BA changes differ in what
they emphasize. For Bilge on products, 84 individual errors were corrected and 46 correct
decisions were lost. The net gain in ordinary accuracy was 3.17 points, whereas the gain in BA
was 9.26 points because the smaller low-rating class carried more weight per review.

\subsubsection{Threshold transfer changed which model led in balanced accuracy}\label{sec:3.1.6}

On new products, Qwen assigned high ratings to only 105 reviews, of which 104 were correct. It
identified 350 of 351 low ratings but only 104 of 849 high ratings. This produced 37.83\%
ordinary accuracy and 55.98\% BA. Yet its word AUROC reached 95.52\%, compared with 84.24\% for
Bilge (Table~\ref{tab:9}). The Qwen advantage in AUROC was 11.28 points on products
(9.04--13.74) and 1.10 on movies (0.35--1.87).

\begin{table}[!htbp]
\centering\small
\caption{Discrimination and retrospective transfer of word thresholds.}\label{tab:9}
\renewcommand{\arraystretch}{1.14}
\setlength{\tabcolsep}{3pt}
\begin{tabular*}{\linewidth}{@{\extracolsep{\fill}}llrrrrr@{}}
\toprule
\textbf{Domain} & \textbf{Model} & \textbf{AUROC} & \textbf{Zero} & \textbf{Cutoff} & \textbf{Transfer} & \textbf{Change} \\
\midrule
Movies & Bilge & 97.08 & 91.84 & $-0.0248$ & 91.68 & $-0.16$ \\
Movies & Qwen & 98.18 & 74.58 & $-1.4408$ & 94.75 & 20.16 \\
\addlinespace[3pt]
Products & Bilge & 84.24 & 76.16 & 0.0561 & 74.99 & $-1.17$ \\
Products & Qwen & 95.52 & 55.98 & $-2.0084$ & 90.51 & 34.53 \\
\bottomrule
\end{tabular*}
\floatnote{AUROC and BA are percentages on new reviews with \mbox{T1+T4}. Transfer uses the
midpoint of the class medians from 1,200 original pairs per domain. Changes are in percentage
points. Full-precision cutoffs were used in all computations.}
\end{table}

\begin{figure}[!htbp]
\centering
\includegraphics[width=\linewidth]{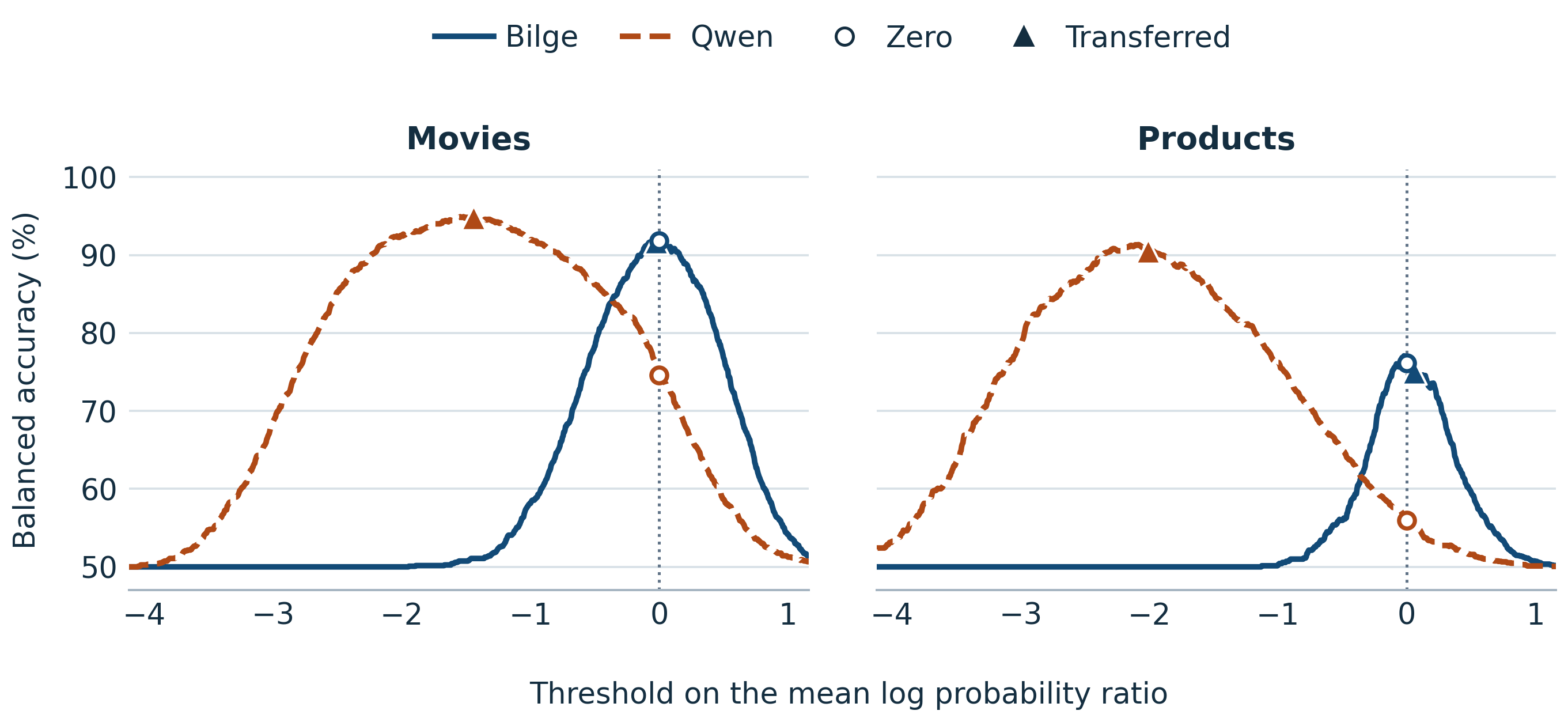}
\caption{Balanced accuracy across decision thresholds for the pooled word scores.}\label{fig:3}
\floatnote{Curves use the same new reviews and \mbox{T1+T4} scores throughout. Circles show the
zero cutoff and triangles the cutoff from earlier pairs. For Bilge the two points nearly
coincide. The curves illustrate sensitivity. Their peaks were not used to choose the
transferred cutoffs.}
\end{figure}

The class medians on the matched sample placed Qwen's transferred cutoff well below zero in
both domains. Applying these values increased BA by 20.16 points on movies (17.99--22.25) and
34.53 on products (32.49--36.53). Bilge's changes were $-0.16$ ($-0.75$ to 0.34) and $-1.17$
($-2.44$ to 0.50). With transferred cutoffs, Qwen led by 3.07 points on movies (1.40--4.74) and
15.52 on products (12.39--18.35). Changing a common cutoff leaves the ordering of all reviews
within a model unchanged (Figure~\ref{fig:3}).

The AUROC pattern was more consistent across the tested word prompts than the zero-threshold
decisions. Qwen had higher AUROC in 11 of the 12 individual template comparisons and in all six
comparisons using the controlled template pairs. Bilge's advantage with the original word
prompts was specific to classification at the zero cutoff.

We repeated this exploratory comparison with a common budget of 120 labels per rule. In each of
10,000 draws per domain we sampled 60 original pairs without replacement, used the same pairs
to estimate each model's median midpoint for each response rule and held the new reviews fixed.
With words, the median Qwen advantage was 3.07 points on movies and 15.37 on products. The
central 95\% of differences spanned 2.57--3.92 and 14.04--16.48 points, respectively. These
ranges describe variation in the choice of labeled pairs. They exclude test-sample uncertainty.
Qwen also led at the median under both fixed \mbox{A/B} orders.

Using the movie cutoffs on new products reduced Qwen's advantage to 7.14 points (4.19--10.18).
With product cutoffs on new movies, Qwen led by 1.43 points ($-0.40$ to 3.27). This direction
of transfer left the ordering of the classifiers uncertain. Both comparisons use thresholds
fitted to earlier pairs from a different domain and the original \mbox{T1+T4} word scores.

\subsubsection{Supervised benchmarks and sensitivity checks}\label{sec:3.1.7}

TF-IDF logistic regression achieved 90.58\% BA on matched movies, 91.13\% on matched products
and 79.04\% on matched hotels. It reached 91.16\% on new movies and 92.40\% on new products. On
movies, its paired difference from Qwen under \mbox{A/B} mapping averaging was $-1.49$ points
($-3.20$ to 0.22). On products, it exceeded the same rule by 8.33 points (6.33--10.23). The
classifier using only matching features scored 50\% by construction on the matched data and
53.02\% and 56.61\% on the new movies and products.

Explicit ratings could make the prediction task easier. We searched for numeric fractions and
for a digit or a Turkish number word from one through five followed by a word for stars or
points. Excluding entire matched pairs with either cue left 999 movie and 1,164 product pairs,
with $\Delta$ of 24.12 and 25.47 points. Excluding 119 new movie reviews and 12 new product
reviews left estimates of 25.93 and 22.49 points. These patterns can miss indirect rating
statements or flag unrelated quantities.

We also reanalyzed the original matched data using the layout-specific pilot offsets.
Mean-margin centering reduced $\Delta$ from 25.35 to 24.96 points on movies and from 25.40 to
19.42 on products. The corresponding probability-based estimates were 25.21 and 19.33 points.
The interaction persisted in those samples, although its magnitude on products depended on the
adjustment.

At either text similarity threshold, one new low-rated movie review matched an earlier record.
No two new reviews reached either threshold. After exclusion, $\Delta$ was 26.69 points for
movies and remained 22.00 for products. These checks address similar strings. They cannot
establish that different accounts or items generated the reviews.

\subsubsection{Which reviews changed class?}\label{sec:3.1.8}

We compared the fixed A-first M decision with the pooled word decision to obtain one prediction
from each rule per review. For Bilge on new low-rated movies, 240 reviews changed from
incorrect to correct and three changed in the other direction. For Qwen on new high-rated
products, 417 changed from correct to incorrect and none changed from incorrect to correct.
These transitions locate the main losses within particular rating groups.

For illustration, we selected up to five records per domain, model, true class and joint
correctness category by a fixed hash order, yielding 123 review--model entries. One low-rated
movie reviewer briefly expressed a lack of engagement through negation. Another low-rated
reviewer praised a product but found the size unsuitable. In both cases Bilge was correct only
with words. A high-rated product reviewer praised a quick reply from the seller and timely
delivery of an access code. Qwen was correct only with \mbox{A/B}. Such cases show that changes
occur even with clear evaluative language. The examples are paraphrases, with no human-coded
prevalence estimates or attribution of errors to a particular linguistic feature.

\FloatBarrier

\subsection{Discussion}\label{sec:3.2}

\subsubsection{Choosing an evaluation rule}\label{sec:3.2.1}

For the original \mbox{A/B} prompts, Bilge gained more from changing which letter denoted high.
Qwen still made more accurate decisions under both strategies. A large gain can arise when the
alternative rule has a serious failure. In the product data one assignment yielded only high
predictions from Bilge and the other only low predictions. Averaging their accuracies masks
this failure. Reporting the recall of each class under each assignment makes it visible.

The two movie assignments show why the next diagnostic should be the ordering of scores. When
that ordering is useful, a separate labeled sample can help locate a cutoff. When the ordering
runs in the opposite direction, adjusting a threshold has limited value. Which case applies
cannot be read from a balanced accuracy near 50\%. The decomposition in Section~\ref{sec:2.2.3}
locates changes in the decisions without assuming a particular internal cause.

The CalibraEval ablation~\cite{hli2025} shows that the value of consistency across identifier
swaps varies by model. We observe a related dependence even when the evaluator simply averages
two layouts per template. The results for Bilge help explain why the choice matters. A
preference for one letter, as observed in a separate Bilge evaluation~\cite{ocalan2026}, can push
all decisions into one class. The movie results show that counting letter choices alone would
miss a second problem. Which letter denotes high can also affect how well the scores order the
reviews.

The prompt comparisons also explain how a ranking can reverse even when the shift associated
with the response format changes little. Under \mbox{T3+T2}, Bilge started almost 40 points
behind Qwen on movies. Scoring the rating words narrowed that gap by 30.94 points. Under
\mbox{T1+T4} a similar shift of 32.06 points was enough to overcome a much smaller initial gap
of 14.81. The starting gap explains why similar changes in relative accuracy produced different
winners.

The cutoff analyses differ in their access to labels. The A-first thresholds used 120 training
reviews and were fixed before the replication. We estimated the later thresholds after
inspecting the results, using earlier evaluation labels. The smaller 60-pair exercise tests the
sensitivity to label availability. A prospective trial on an unseen source would be needed to
assess deployment under a platform change. A cutoff chosen for classification accuracy does not
establish probability calibration.

Liusie et~al.~\cite{liusie2023} showed that a model's prior preference for a label word can bias its
predictions when classification relies on raw label-word probabilities. The Qwen product scores
illustrate the practical consequence. At zero the model recovered only 104 of 849 high ratings,
yet it ranked the two classes more accurately than Bilge. A researcher selecting a model to
sort reviews would therefore reach a different decision from one selecting a classifier with a
fixed zero cutoff.

\subsubsection{Consequences for review-based systems}\label{sec:3.2.2}

Review text can inform recommendation models~\cite{ni2017}. Interaction histories can also
reveal preferences for popular and niche items, as in SUPER~\cite{yavruetal2026}. A system that first
classified reviews to select positive interactions would obtain quite different inputs from the
two models. At the zero word threshold under \mbox{T1+T4}, it would retain 105 of the new
product reviews with Qwen and 834 with Bilge.

A team building such a pipeline could check class-specific recall and the proportion of reviews
retained before choosing a model. If it only needs to order reviews, it should examine
discrimination directly. If it needs a binary decision, it must select a cutoff on separate
data and report its errors under the intended class distribution. We did not observe downstream
rankings or exposure, so the present estimates cannot quantify an effect on recommendation
quality or fairness.

\subsubsection{Limits of the evidence}\label{sec:3.2.3}

The additional reviews come from the same corpora as the matched sample. Excluding earlier
observations changes the remaining pool, and the HUMIR creators had already balanced their
movie data. The replication changes matching and class composition together. It cannot identify
their separate effects or estimate accuracy at the original platform prevalence. Repeated
authors or items could narrow the review-level intervals artificially. The text check cannot
exclude paraphrases, shared authorship or overlap with model pretraining.

The results cover two base checkpoints, six related templates, one language and the extremes of
rating scales. They provide no basis for ranking Turkish-first and multilingual models in
general. Dropping letters changes both the visible options and the tokens scored. Our format
comparison captures that combined change. The simultaneous band describes review sampling for
the specified 18 comparisons. It cannot account for choosing a different response vocabulary,
another scoring rule or a new set of models. The pooling results in Appendix~\ref{sec:B}
illustrate the importance of that distinction.

\FloatBarrier

\section{Conclusion}\label{sec:4}

On the original prompt pair, varying the class assigned to each letter improved Bilge's
balanced accuracy more than Qwen's. The difference recurred on previously unused movie and
product reviews. Qwen retained the higher accuracy under both \mbox{A/B} strategies. At zero,
averaging log probability ratios for Turkish words moved the gap toward Bilge in all 18
combinations. The winner depended on the initial gap. Even two assignments that both yielded
near-chance accuracy produced sharply different score rankings. For a reproducible comparison,
an evaluator should specify the layouts and cutoff, report the class decisions under each
assignment and check whether the scores order the reviews correctly.

\FloatBarrier

\appendix
\renewcommand{\thetable}{\thesection\arabic{table}}
\renewcommand{\theHtable}{\thesection.\arabic{table}}
\setcounter{table}{0}

\section{Prompts and reproducibility}\label{sec:A}

\subsection{Constructing the six Turkish templates}\label{sec:A.1}

Each prompt joins two blocks separated by a blank line. The review block places the original
text one line below the lead in Table~\ref{tab:A1}. The task block puts the question and each
option on separate lines. The cue follows the second block after one newline for \mbox{T1/T2}
and two for the other pairs.

\begin{table}[!htbp]
\centering\small
\caption{Wording held constant within each block-order comparison.}\label{tab:A1}
\renewcommand{\arraystretch}{1.14}
\setlength{\tabcolsep}{5.5pt}
\begin{tabularx}{\linewidth}{@{}lP{.20\linewidth}LP{.14\linewidth}@{}}
\toprule
\textbf{Pair} & \textbf{Review lead} & \textbf{Question or instruction} & \textbf{Cue} \\
\midrule
\mbox{T1/T2} & Kullanıcı yorumu: & Yorumu yazan kişinin verdiği puan hangi gruptadır? & Yanıt: \\
\addlinespace[2pt]
\mbox{T3/T4} & Yorum: & Bu yorumun yazarının verdiği puanı tahmin edin. & Puan grubu: \\
\addlinespace[2pt]
\mbox{T5/T6} & Yorum metni: & Yazarın verdiği puan hangi gruba girer? & Cevap: \\
\bottomrule
\end{tabularx}
\end{table}

Table~\ref{tab:A2} shows T1 with A first and assigned to high. The prompt ends at the final
colon.

\begin{table}[!htbp]
\centering\small
\caption{Example of the review-first prompt T1.}\label{tab:A2}
\renewcommand{\arraystretch}{1.14}
\setlength{\tabcolsep}{7.5pt}
\begin{tabularx}{\linewidth}{@{}*{2}{>{\raggedright\arraybackslash}X}@{}}
\toprule
\textbf{Turkish prompt} & \textbf{English gloss} \\
\midrule
Kullanıcı yorumu: & User review: \\
\{metin\} & \{text\} \\
\addlinespace[6pt]
Yorumu yazan kişinin verdiği puan \mbox{hangi gruptadır?} & Which group does the rating given by the author \mbox{of the review fall into?} \\
A) yüksek & A) high \\
B) düşük & B) low \\
Yanıt: & Answer: \\
\bottomrule
\end{tabularx}
\end{table}

\FloatBarrier

T2 places the task before the review. For word scoring the option lines contain only ``yüksek''
and ``düşük'' in either order. Each candidate, letter or word, starts with one space.

\subsection{Computational checks and data availability}\label{sec:A.2}

Source revisions begin with \texttt{5ad088d} (HUMIR) and \texttt{1c60b26} (SentiTurca). Model
revisions begin with \texttt{80a1afc} (Bilge) and \texttt{49e3418} (Qwen). We used Python
3.12.3, PyTorch 2.10.0 with CUDA 12.8 and Transformers 5.12.1. Each model ran in FP32 with TF32
disabled on one RTX PRO 6000 Blackwell. Rescoring 32 \mbox{A/B} inputs per model changed no
sign. Absolute differences stayed below 0.00005.

The matched study yielded 115,200 margins. The extension contains 288,000 new-sample scores,
38,400 new word scores on earlier reviews and 76,800 reused \mbox{A/B} margins. From these
403,200 rows we reproduced 344 metrics, 112 contrasts, 14,400 decisions, four frozen thresholds
and 123 error-index entries. Pilot and technical runs are excluded.

The package contains the dated plan, 60 prompt layouts, full revisions, sampling seeds, hashed
identifiers, margins and analysis scripts. The source
repositories~\cite{ucannd,turkishnlpsuitend,demirtasnd,tubitakbilgemnd,qwenteamnd} supply the original inputs under their
respective access conditions. The score analyses require neither model weights nor review text.

Rebuilding the sample, screening for similar texts and fitting the reference classifiers
require the source files. The package provides aggregate similarity counts and excludes review
text. Refitting the two reference classifiers reproduced all matched class decisions. The
largest absolute change in a continuous score relative to the original matched archive was
0.00087 for product TF-IDF. We paraphrase examples to avoid quoting reviewers.

\FloatBarrier

\setcounter{table}{0}

\section{Sensitivity of the results to analysis choices}\label{sec:B}

\subsection{Averaging scores across prompts}\label{sec:B.1}

Across the 2,400 T4 product prompts per model, the median combined probability of the two
Turkish word tokens was 0.59\% for Bilge and 28.89\% for Qwen. This measures the probability of
two exact continuations with a leading space. It does not measure free generation.

The three scores in Section~\ref{sec:2.2.6} agree in sign for a single prompt. When pooled, the
within-pair difference compresses extreme log ratios. The full-vocabulary difference also
weights prompts by total candidate probability (Table~\ref{tab:B1}).

\begin{table}[!htbp]
\centering\small
\caption{Sensitivity of the model ranking to the score averaged across prompts.}\label{tab:B1}
\renewcommand{\arraystretch}{1.14}
\setlength{\tabcolsep}{3pt}
\begin{tabular*}{\linewidth}{@{\extracolsep{\fill}}lrrrr@{}}
\toprule
\textbf{Score} & \textbf{Movie gap} & \textbf{Product gap} & \textbf{Word leads} & \textbf{Positive shifts} \\
\midrule
Log probability ratio & +17.25 & +20.18 & 11/18 & 18/18 \\
Within-pair difference & +17.09 & +20.36 & 10/18 & 18/18 \\
Full-vocabulary difference & $-0.93$ & +13.61 & 3/18 & 15/18 \\
\bottomrule
\end{tabular*}
\floatnote{Gaps are word BA for Bilge minus Qwen in percentage points on \mbox{T1+T4}. Word
leads count conditions in which Bilge scored higher with words. Positive shifts count
conditions in which the word gap exceeded the mean \mbox{A/B} M gap. Both counts use all 18
domain-by-pair combinations at zero.}
\end{table}

With full-vocabulary differences, the movie word gap at \mbox{T1+T4} had a 95\% interval of
$-3.77$ to 1.91 points. Bilge led in none of the nine movie pairs. Under this rule, \mbox{A/B}
$\Delta$ at \mbox{T1+T4} was 20.74 points on movies (18.87--22.53) and 20.27 on products
(17.91--22.50).

\subsection{Sensitivity to the removal of individual reviews}\label{sec:B.2}

Each review contributes Bilge's gain in mean correctness from R to M minus Qwen's gain. For a
fixed removal count, we tried every allocation across classes that retained both classes.
Removing the largest contributions in each class minimizes each retained mean. We took the
smallest equally weighted average over all allocations.

Removing any 120 of 1,200 new reviews left $\Delta$ at or above 21.90 points for movies and
12.38 for products. A nonpositive $\Delta$ required at least 444 movie or 244 product removals.
These bounds concern fixed predictions. They cannot correct intervals for dependence.

\FloatBarrier

\section*{Author contributions}\addcontentsline{toc}{section}{Author contributions}

The sole author is responsible for the study design, data selection, software, formal analysis,
visualization, interpretation and manuscript preparation.

\section*{Acknowledgement}\addcontentsline{toc}{section}{Acknowledgement}

The author received no external funding or other support for this study.

\section*{Conflict of interest}\addcontentsline{toc}{section}{Conflict of interest}

The author declares no conflict of interest.

\begingroup
\small
\phantomsection

\endgroup

\end{document}